\pdfoutput=1
\documentclass[conference]{IEEEtran}
\usepackage{cite}
\usepackage{amsmath,amssymb,amsfonts}
\usepackage{graphicx}
\usepackage{textcomp}
\usepackage{xcolor}
\usepackage{booktabs}
\usepackage{subcaption}
\usepackage{url}
\usepackage{stfloats}

\begin{document}

\title{Cognitive Chunking in Digital Brains? Function-Specific Expert Sets in Mixture of Experts Language Models (Preliminary Report)}

\author{\IEEEauthorblockN{Jei Blanchard}
\IEEEauthorblockA{\textit{Department of CISE} \\
\textit{University of Florida} \\
Gainesville, FL, USA \\
jjb@eng.ufl.edu}
}

\maketitle

\begin{abstract}
Mixture of Experts (MoE) language models route tokens to a subset of experts, but it is not yet clear whether routing follows the meaning of the text or what the model does with it. To investigate this, we identified and tested four common functions a model can perform when working on a problem---reading, reasoning, writing, and tool use---across two domains, mathematics (math) and programming (code). We ran Qwen3-30B-A3B on 400 problems under each of the four functions, generating 1,600 traces. We measured expert use by each expert's contribution to layer output, rather than by frequency of selection. We found that function accounted for 48\% of the variation in expert use and domain for 37\%; experts used for different functions within the same problem overlapped less than chance would predict, and the difference persisted for identical tokens. Our results suggest that expert use is organized by function and stable enough across items to support expert caching mechanisms, which would reduce the memory needed to serve these models outside high-performance data centers.
\end{abstract}

\section{Introduction}

Previous work studying expert selection in MoE models has largely focused on grouping by content, e.g., domain~\cite{wang2026dbes} or language~\cite{chen2026multilingualism,bandarkar2026multilingual}. Lasy et al.\ asked in RouterInterp whether experts gather tokens by input similarity or by function~\cite{lasy2026routerinterp}, and Li et al.\ found operation-grouped structure in MoE routers~\cite{li2026structuring}. However, the data are often confounded: a reasoning trace and a reading passage differ in topic and wording, as well as in what the model does with them; they also might be different lengths and of different difficulty.

In this paper, we sought to answer three principal questions: (1) do experts specialize by function when content is fixed?, (2) are the experts that functions use stable across problems such that an observed set on some items predicts use on others?, and, (3) is the pattern sufficiently predictable to enable optimization techniques such as caching? Our hypothesis was that expert sets are specific to activity rather than to content; specifically, we hypothesized that, given the same problem to read, reason about, explain, and act on via tools, different experts would be recruited in a predictable pattern.

Our contributions in this work include (1) a design crossing function with domain on fixed problems; (2) contribution-weighted expert sets, which count each expert by its share of the token's selected-expert contribution rather than by frequency of selection~\cite{wang2026myth}, changing both the sets and the decisions built on them; (3) a census of function-specific sets with bootstrap intervals, label-shuffle nulls, and a token-identity control; and (4) preliminary evidence that expert use can be predicted and used to cache experts.

\section{Background}

In a dense transformer, every token activates the entire set of parameters in every layer; as a result, computation capacity is proportional to the number of parameters in the network. By comparison, a sparse Mixture of Experts (MoE) layer model routes each token to a few, smaller subnetworks called experts. This allows the model to hold far more parameters than it evaluates per token via a router. During training, the router learns to select experts stochastically, rather than via any marked or known meaning. Prior work has associated these experts with content, domain, or language. How and whether experts might cluster around function has not been conclusively determined. Function is difficult to isolate, because any particular function (e.g., reading) typically overlaps with some domain (mathematics) and is written in some language (English); there are also variations in wording and context history.

If expert sets are organized by function, they are potentially stable across problems and thus predictable. Such organic, stochastically-derived behavior has an analogue in models of human cognitive development, particularly in areas of expertise such as programming, for example the Neo-Piagetian model of expertise development~\cite{lister2011concrete,teague2015thesis}. This model describes the mechanism of learning in abstracted chunks which are stored in long-term memory and activated as needed, thereby reducing cognitive load in short-term memory. If this pattern also manifests in sparse MoE models, it presents an opportunity to further reduce resource costs associated with model execution.

\subsection{Mixture of Experts Models}
A sparse MoE layer replaces a single feed-forward network with many smaller feed-forward networks (experts) and a router that sends each token to a small subset of those experts~\cite{shazeer2017outrageously,jacobs1991adaptive}. This design raises the parameter count while holding per-token compute roughly fixed; as a result, it is now used in many models exceeding 30 billion parameters~\cite{jiang2024mixtral,deepseek2024v3,yang2025qwen3}. In the Qwen3-30B-A3B model, for example, each of the 48 layers holds 128 routed experts and sends each token to 8 of them~\cite{yang2025qwen3}. The router is trained jointly with the rest of the model, but the training objective does not assign experts a meaning: any specialization is emergent, and what it tracks is an empirical question.

Most routing studies describe experts by the content they see, often domain~\cite{wang2026dbes} or language~\cite{chen2026multilingualism,bandarkar2026multilingual}. Others argue that routing reflects the geometry of the input representation rather than a content category at all~\cite{wang2026myth}. A complementary line asks whether experts track what the model is doing with an input (an operation or function) rather than what the input is about~\cite{li2026structuring,lasy2026routerinterp}. However, the two are difficult to separate in natural data: a reasoning trace and a reading passage differ in topic, wording, and the activity that produced them. 

\subsection{Cognitive Theory \& Expertise Development}
Accounts of human expertise describe skilled performance as resting on organized knowledge rather than raw capacity~\cite{chase1973perception,ericsson1995ltwm}. With practice, recurring patterns are grouped into chunks and schemas which can be recognized and applied as units, thus reducing the load on working memory~\cite{gobet2001chunking,sweller1988cognitive}. This allows the expert to act without reconstructing every step~\cite{ericsson1995ltwm}. Neo-Piagetian theories describe development as a progression through increasingly abstract levels, tied to limits on working memory and to the formation of central conceptual structures that organize lower-level skills~\cite{case1992staircase,lister2011concrete}. Chunking is one proposed mechanism for raising effective capacity; a larger unit occupies a single `slot', so more can be held in working memory~\cite{miller1956magical,gobet2001chunking}.

The Neo-Piagetian framework has been applied directly to programming in particular. In Lister's account, code tracing provides a baseline. A novice who cannot reliably trace a short program is at the earliest stage; mastery of tracing alone does not yet support general reasoning about code; and only at later stages does that reasoning become abstract and transferable~\cite{lister2011concrete,teague2013thinkaloud}. Related studies find that tracing, explaining, writing, and reversing code are separable skills rather than one ability~\cite{lopez2008relationships,corney2012empirical,teague2014reading}. In the stage account, tracing sits at an earlier stage of expertise development (preoperational) than writing code and abstract reasoning about it~\cite{lister2011concrete,teague2015thesis}.

\subsection{Abstraction \& Reuse in Neural Networks}
Hypotheses and models centered on modularity and conditional computation were presented almost at the outset of neural networks themselves~\cite{jacobs1991adaptive,bengio2013conditional}, of which Mixture of Experts is one current instantiation. How the modules that conditional computation selects are organized is an active area of research~\cite{lasy2026routerinterp,wang2026myth,li2026structuring}.

\section{Methods}

For this paper, we ran an open-weight Mixture of Experts language model on 400 math and programming problems under four functions (reading, reasoning, writing, and tool use), recorded which experts it used for every token, and compared the resulting expert sets across functions and domains.

\subsection{Rationale}
We reasoned that expert sets in MoE models might play a role similar to that of abstractions in human cognition. The analogy is deliberate but limited; a set of experts that recurs for an activity would be analogous to a chunk, and keeping that set in resident memory would be analogous to retrieval. Such sets would be expected to be stable across items, organized by activity rather than content, and reusable across new items.

We used the Neo-Piagetian model as precedent for treating the activities behind the four functions as distinct. Reading a worked solution, reasoning toward one, explaining one in prose, and executing one with tools are different things a model can do with the same problem, and the programming literature already shows that such activities need not share a mechanism. The analogy from a developing novice to a fixed model predicts that expert sets should differ by activity and stay stable across items. If they do, the organization is a resource for serving: it says which experts to keep resident for a planned activity and which to leave in slower memory. If they do not (i.e., if routing follows surface geometry or the input distribution alone), function-planned caching would not help. The crossed design and the controls below are built to tell these cases apart.

\subsection{Study Design}

We held content fixed by presenting each problem under four functions, so differences in expert use within a problem could not come from its topic or difficulty, thus making the activity identifiable. In this study, we utilized Qwen3-30B-A3B in BF16~\cite{yang2025qwen3}, which routes each token to 8 of 128 experts in each of 48 layers. Our 200 math problem items included 160 from MATH-500~\cite{hendrycks2021math,lightman2023verify}, 32 per difficulty level, and 40 from GSM8K~\cite{cobbe2021gsm8k}; our 200 code problem items included 100 each from HumanEval+~\cite{chen2021codex,liu2023evalplus} and MBPP+~\cite{austin2021mbpp,liu2023evalplus}. Each item was run under the four functions---\textit{Reading}, \textit{Reasoning}, \textit{Writing}, and \textit{Tool Use}---giving 400 traces per function and 200 per condition (function $\times$ domain), 1,600 traces in total (Table~\ref{tab:functions}). Each finished trace was then fed through the model a second time in a single prefill pass, which records the norm of each selected expert's output. We keep every routing row on that one prefill path: the decode and prefill paths differ at BF16 near-ties (the selected top-8 sets differ in 15--36\% of rows, about 1--3\% of router weight), so mixing the two would confound conditions with numerics.

The four functions correspond to stages of a model's work on a single problem: reading an existing solution, reasoning to a new one, explaining one in prose, and executing one with tools. They span taking in text, generating text, and acting on text, which prior routing work treats as separate axes~\cite{li2026structuring,lasy2026routerinterp}; holding the problem fixed makes them comparable within an item. The set is not exhaustive: planning, verification, and multi-step agent control are obvious omissions, and we return to them in the limitations.

\begin{table*}[!t]
\caption{Functions (every item runs under all four).}
\label{tab:functions}
\centering
\begin{tabular}{lllll}
\toprule
Function & Model is given & Model does & Thinking & Tokens analyzed \\
\midrule
Reading & \textbf{Problem + worked solution / reference code} & Reads the passage (prefill only) & Off & Passage \\
Reasoning & Problem only & Constructs a solution (no tool use) & \textbf{On} & Thinking \\
Writing & \textbf{Problem + answer / reference function} & Explains for a student & Off & Explanation (first 384 tokens) \\
Tool Use & Problem + Python tool & Constructs a solution (up to 5 tool rounds) & Off & Tool calls and results \\
\bottomrule
\end{tabular}
\end{table*}

Decoding follows Qwen3's recommended sampling and is seeded per trace. The reasoning function has a budget of 16,384 thinking tokens plus 4,096 answer tokens; 5 of 400 reasoning traces reached the thinking cap. Accuracy was 187/200 (math) and 172/200 (code) for reasoning, and 154/200 (math) and 155/200 (code) for tool use.

\subsection{Measurements and Controls}

\textbf{Expert Contribution.} We measured expert use by \textbf{\textit{contribution}}: an expert's router weight times the norm of its output, as a share of the total over the token's eight selected experts (the eight shares sum to 1; this is not a share of the whole layer's output). A trace's \textit{usage} of an expert is its mean contribution over the trace's analyzed tokens; a condition (function $\times$ domain) averages its traces with equal weight per item.

\textbf{Coverage Set and Overlap.} Following the top-$P$ set approach of Wang et al.~\cite{wang2026myth}, which counts selections, a condition's $P$\% coverage set in a layer is the smallest set of experts whose summed usage reaches $P$; we report $P$ = 80\%, 90\%, and 95\%. The \textit{shared core} is the set of experts in all eight conditions' 80\% sets. We compare sets by the Jaccard index~\cite{jaccard1912distribution}, and also report the intersection over the smaller set, with and without the core removed.

\textbf{Uncertainty and Nulls.} Four quantities answer different questions, and we keep them separate: 
\begin{itemize}
\item \textit{Bootstrap interval (how precise is the estimate?).} We resample items with replacement within domain, 1,000 times, keeping each item's four traces together, and report the 2.5th--97.5th percentile of the statistic. This describes item-sampling variability.
\item \textit{Label-shuffle null (what does ``no function signal'' look like?).} We permute the four function labels within each item, 1,000 times; every condition's sets are rebuilt from the permuted labels and the same statistic is recomputed. Real function pairs overlap 0.35--0.71; the null mean is 0.89--0.90, and all 12 pairs fall below every one of the 1,000 permutations ($p < 0.001$). This is the null for the set comparisons.
\item \textit{Token-identity control (is it just wording?).} We split each domain's items into two halves by a hash of the item name. For token IDs that occur at least five times in each half under at least two functions, we compare the same token's expert use across functions with its use across the two halves within a function (total-variation distance on contribution); a function counts for a token only if the token occurs at least five times in each half under it. The cross-function distance is 1.82$\times$ larger in math (95\% CI [1.75, 1.90]) and 1.88$\times$ in code ([1.81, 1.96]); counting every function in which a token occurs at all gives 1.71$\times$ and 1.81$\times$.
\item \textit{Noise floor (how much does the implementation move the numbers?).} The same forward computation through a different expert kernel moves next-token distributions by a mean KL of 0.0021 nats per token (top-1 agreement 99.1\%). This is a floor for interpreting fidelity differences in the offloading results, not a null for the census.
\end{itemize}

\section{Findings}

\textbf{Token-identity control.} For 461 math and 523 code token IDs that occur at least five times in each half of the items under at least two functions, the same token's mean routing differs 1.82$\times$ (math, 95\% CI [1.75, 1.90]) and 1.88$\times$ (code, [1.81, 1.96]) more between functions than between the two halves of the same function's traces (total-variation distance on contribution); the ratio is similar in early, middle, and late layers (1.8--1.9). Excluded: 8 math tool-use traces in which the model answered without calling the tool.

\textbf{Causal test.} To test whether function-specific experts are needed and not only used, we split items in half by a hash of the item name. On one half we chose, for each condition and layer, the 8 experts most specific to that function (mean contribution in the function minus the mean of the other three functions in the same domain). On 25 items per domain from the other half (198 traces) we switched those experts off at every layer, letting the router choose among the remaining experts, and measured the loss (teacher-forced negative log-likelihood) on each trace's own analyzed tokens. Removing a function's own experts raised the loss on that function's tokens more than removing any other function's experts in all 8 conditions (by 0.53 nats on average, a factor of about 2.1; sign test $p = 0.008$), and about 3$\times$ more than removing a control set matched on each expert's overall use. Loss was scored on each trace's first 4,096 tokens, which shortens 11 long reasoning traces.

\begin{figure*}[!t]
\centering
\includegraphics[width=\textwidth]{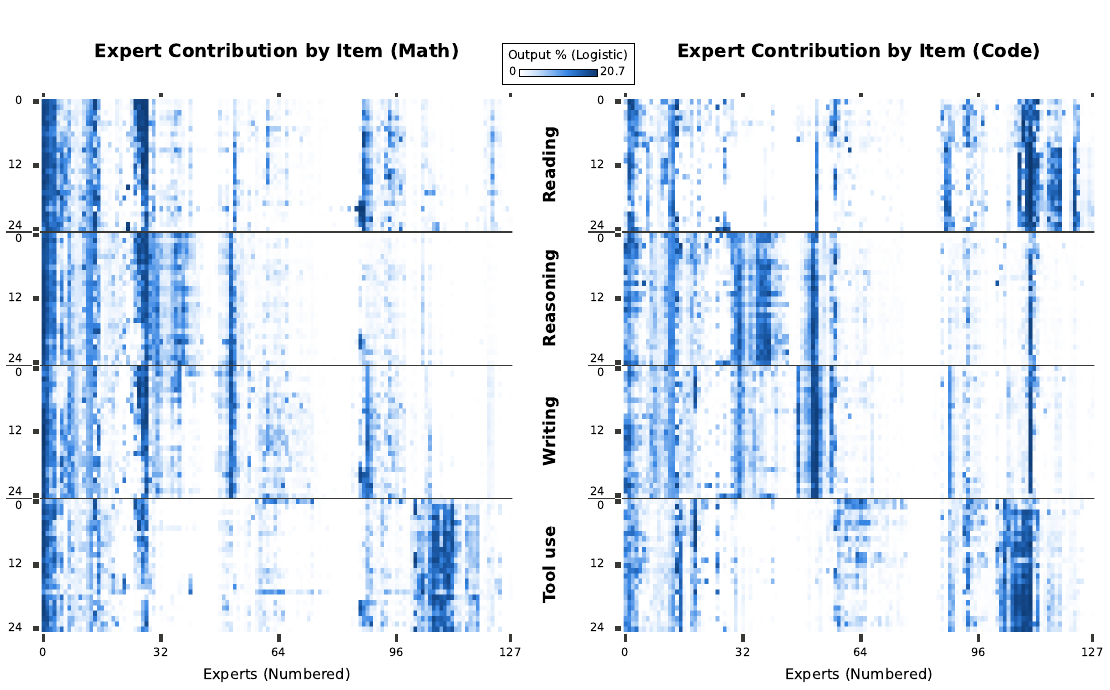}
\caption{Example (layer 24) of expert contribution by function and domain across 25 items (sorted).}
\label{fig:grid}
\end{figure*}

\begin{figure}[!t]
\centering
\begin{subfigure}{\columnwidth}
\includegraphics[width=\linewidth]{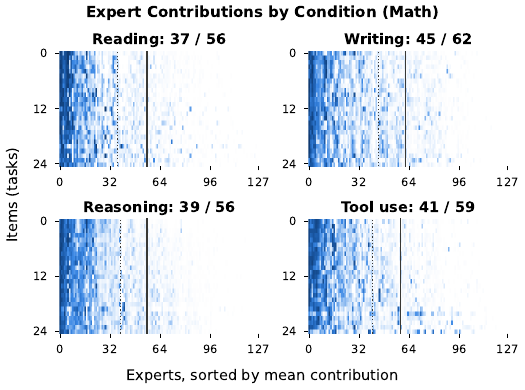}
\caption{Math}
\end{subfigure}

\medskip
\begin{subfigure}{\columnwidth}
\includegraphics[width=\linewidth]{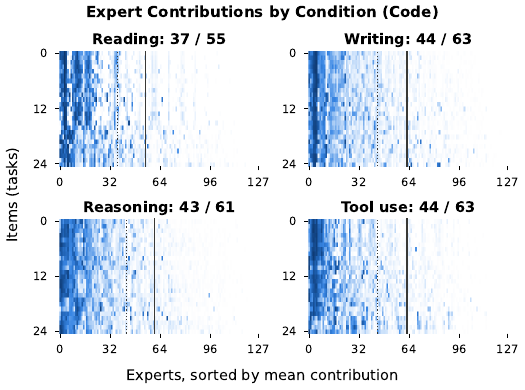}
\caption{Code}
\end{subfigure}
\caption{Expert contributions by condition at layer 24, (a) math and (b) code. In each panel, experts are sorted by their mean contribution on held-out items; the dotted and solid lines mark where the experts to their left account for 80\% and 90\% of that condition's work (37--45 and 55--63 of 128 experts; each panel title gives its two counts). These are layer-24 counts; the census numbers in the text average over all 48 layers.}
\label{fig:heads}
\end{figure}

Function shapes expert use more than domain does: of the variation in condition-mean contribution, function accounts for 48\% (95\% CI 47--50\%), domain for 37\%, and their interaction for 15\% (Table~\ref{tab:variance}). Expert sets are large but function-specific (Fig.~\ref{fig:grid}). Covering 90\% of a condition's contribution takes 47--59 of 128 experts per layer (mean 55; Fig.~\ref{fig:heads} shows layer 24), around a shared core of about 7 experts used by every condition. With the core removed, the sets of different functions on the same items overlap with a Jaccard index of 0.35--0.71, well below the label-shuffle null of 0.89--0.90 (Table~\ref{tab:overlap}). Tool use is the most distinct function in math, and reasoning and writing the most alike in both domains. The difference is not a matter of wording: the same token is routed about 1.8--1.9 times more differently across functions than within one. How expert use is counted matters. Counting selections, as in~\cite{wang2026myth}, gives sets of 64 experts per layer at 90\%, while weighting by contribution gives 55, 8.5 fewer (13\%); the function-versus-domain split is the same under all three measures (Table~\ref{tab:measures}).

\begin{table}[!t]
\caption{Function vs.\ domain. Share of variance in condition-mean expert use (95\% bootstrap interval), 1,592 traces.}
\label{tab:variance}
\centering
\begin{tabular}{llll}
\toprule
Measure & Function & Domain & Interaction \\
\midrule
Contribution & 48\% [47, 50] & 37\% [36, 39] & 15\% [14, 15] \\
Router weight & 49\% [47, 50] & 36\% [35, 38] & 15\% [14, 16] \\
Selection frequency & 49\% [47, 50] & 37\% [36, 39] & 14\% [13, 15] \\
\bottomrule
\end{tabular}
\end{table}

\begin{table}[!t]
\caption{Function-specific overlap (contribution, 90\% sets, core removed). Jaccard between same-domain function pairs; label-shuffle null 0.89--0.90 for every pair; all 12 below every one of 1,000 shuffles ($p < 0.001$). Bootstrap interval half-width about $\pm$0.03.}
\label{tab:overlap}
\centering
\begin{tabular}{lll}
\toprule
Pair & Math & Code \\
\midrule
Reasoning -- writing & 0.70 & 0.71 \\
Reading -- writing & 0.67 & 0.48 \\
Reading -- reasoning & 0.65 & 0.44 \\
Reading -- tool use & 0.41 & 0.54 \\
Writing -- tool use & 0.41 & 0.45 \\
Reasoning -- tool use & 0.35 & 0.39 \\
\bottomrule
\end{tabular}
\end{table}

\begin{table*}[!t]
\caption{Three ways to count expert use. Coverage-set size in experts per layer (of 128), mean over the 8 conditions (range); shared core; mean core-removed Jaccard over the 12 same-domain function pairs at 90\%.}
\label{tab:measures}
\centering
\begin{tabular}{llllll}
\toprule
Measure & 80\% & 90\% & 95\% & Core & Jaccard \\
\midrule
Selection frequency (as in~\cite{wang2026myth}) & 46.7 (39--52) & 63.6 (56--69) & 77.1 (71--82) & 6.9 & 0.54 \\
Router weight & 42.9 (34--47) & 59.6 (51--65) & 73.3 (66--78) & 6.3 & 0.53 \\
Contribution & 38.6 (31--43) & 55.1 (47--59) & 69.4 (62--74) & 6.6 & 0.52 \\
\bottomrule
\end{tabular}
\end{table*}

\section{Discussion}

Function shapes expert use beyond content, and how expert use is counted changes both the sets and the decisions built on them.

\begin{itemize}
\item \textbf{The function axis is a stage axis.} Reading takes in text, reasoning thinks, writing produces prose, and tool use acts. The thinking-to-answer transition inside a reasoning trace is itself visible in routing: the thinking and the answer after it share only 0.45 (math) and 0.24 (code) of their core-removed 90\% sets, against a 0.91 / 0.89 label-shuffle null. Expert structure tracks what the model is doing at that moment, not only the problem.
\item \textbf{Contribution weighting is not cosmetic.} Counting selections gives 90\% sets of 64 experts per layer; weighting by contribution gives 55, 8.5 fewer (13\%), and contribution-based selection rules remove about half the would-be cache misses (Table~\ref{tab:rules}). The function-versus-domain split is the same under all three measures (Table~\ref{tab:measures}).
\item \textbf{The structure is usable.} About 7 experts per layer are used by every condition; the rest is function-specific. That is the split a function-planned cache needs.
\end{itemize}

\begin{table*}[!t]
\caption{Selection rules vs.\ the full model (resident set = condition's top 60 of 128 experts per layer). Loss is mean negative log-likelihood per token (nats) on 80 human-written passages (MATH-500 worked solutions, reference code), relative to the full model; negative is better.}
\label{tab:rules}
\centering
\begin{tabular}{lll}
\toprule
Rule & Change in loss on human-written text (95\% CI) & Would-be misses removed \\
\midrule
Noise floor (other kernel) & $-0.003$ [$-0.006$, 0.000] & --- \\
Skip non-resident picks under 8\% of contribution & $-0.001$ [$-0.006$, $+0.005$] & 45\% \\
Re-rank: 8 experts by expected contribution & $-0.013$ [$-0.019$, $-0.007$] & --- \\
Cache-aware re-rank (resident scores $\times$1.5) & $-0.016$ [$-0.023$, $-0.010$] & 47\% \\
4-bit experts (round to nearest, groups of 128) & $+0.022$ [$+0.013$, $+0.031$] & --- \\
\bottomrule
\end{tabular}
\end{table*}

One caveat governs the first point: reasoning is the only stage that runs with thinking on. Restricting the analysis to the three thinking-off stages, function still explains 42\% of the variation (domain 41\%), and all three pairwise overlaps stay below 0.59 against a 0.84--0.85 label-shuffle null ($p < 0.005$). A full comparison, each generating stage with thinking on and off, is in progress.

\section{Ongoing Work: Expert Offloading (Preliminary)}

Systems that run MoE models with experts in slower memory cache recently used experts and prefetch likely ones~\cite{eliseev2023fast,hwang2023pregated}. Function-level structure suggests planning the cache by function instead. In preliminary tests on simulated caches, function-specific resident sets ranked on one set of problems worked as well on new problems (miss rates within 0.1 point on 372 new traces), and switching the resident set when the model moves from thinking to answering cut answer misses from 19.7\% to 12.1\% (13.6\% if the writing condition's set is used instead). Choosing experts by contribution also helps (Table~\ref{tab:rules}): skipping small contributors that are not resident ties the full model on human-written text while removing 45\% of would-be misses, and favoring resident experts among those with the largest expected contribution predicts the text slightly better than the full model while removing 47\%. On 39 held-out problems, no rule changed an answer from right to wrong; the cost was 4--13\% longer reasoning. We are building a working prototype to measure response times.

\section{Limitations and Future Work}

\textbf{Scope.} These results come from one model, Qwen3-30B-A3B in BF16, with 128 experts per layer and 8 selected per token. Models with many more, smaller experts may organize differently, and we cannot tell from this evidence whether the structure belongs to this model family, this scale, or Mixture of Experts routing in general. The four functions are our choice: they cover common activities but leave out planning, verification, retrieval, and multi-step agent control, and a different set of functions might partition the same experts differently. The prompts are hand-written, and we did not test how much the sets move under paraphrase.

\textbf{Design confounds.} The conditions differ in more than the function. Reasoning is the only stage with thinking on, and the conditions analyze different token types: the passage for reading, thinking for reasoning, the answer for writing, tool calls and results for tool use. Function and token type are therefore collinear, and we did not run a token-type-matched version. Restricting the analysis to the three thinking-off stages, function still explains 42\% of the variation in expert use (domain 41\%), and the three pairwise overlaps stay below 0.59 against a 0.84--0.85 label-shuffle null ($p < 0.005$), so the function effect is not only thinking mode; a full comparison, each generating stage with thinking on and off, is in progress. Reading is prefill-only and has no thinking-on variant. Writing is capped at 384 tokens, and 351 of its 400 traces reached the cap.

\textbf{Measurement.} The routing analyzed is from the prefill re-run, not the generation path. The two paths can select different top-8 sets at BF16 near-ties (15--36\% of rows, about 1--3\% of router weight), which is why every row is kept on one path, but the analyzed rows are not the exact rows that produced the text. Each item-function was generated once, so routing variability across samples is not measured for the census. The census averages over items and layers, and the figures show layer 24 as an example. Eight math tool-use traces are excluded because the model never called the tool, leaving 1,592 of 1,600. The variance decomposition is descriptive: it summarizes how much of the variation in condition-mean use is associated with function, domain, and their interaction, not which factor causes which decision. The benchmarks may overlap with the model's training data; we measure routing, not benchmark generalization.

\textbf{Offloading.} The offloading results are simulated caches, not a running prototype. Resident sets were ranked on pilot items and replayed; selection rules were tested on 39 items with one sample each, plus a paired follow-up on borderline items. Timing is not measured.

\textbf{Future work.} The function-by-mode design is in progress: reasoning with thinking off, and writing and tool use with thinking on, so that each generating stage is observed in both modes, plus two ways of reading with thinking on. The causal test above measures loss; measuring accuracy under the same ablations would show whether the sets are necessary for solving problems, not only for predicting text.

At the token level, the item-to-item variation within a function is unresolved. Items choose between alternative experts in the same block, and the alternatives could be redundant stand-ins or content-driven specialists; a token-level test of co-firing and token content would separate them. If they are content-driven, per-item sets and more dynamic cache slots become attractive; if they are stand-ins, a smaller resident set may suffice. Scaling is the third direction: models with many more, smaller experts are the likely deployment target, and the same design can be repeated on them, with more domains (science, humanities), more languages, and more functions. On the systems side, the next step is a working offloading prototype that measures tokens per second with a function-planned resident set, prefetch from the previous layer, and dynamic slots; that is what turns the cache simulations into a practical result.

\bibliographystyle{IEEEtran}
\bibliography{refs}

\end{document}